\pdfoutput=1
\documentclass{scirobotics-arxiv}             %

\headerlabel{Preprint}
\articletype{Research Article}

\kicker{Legged robotics}

\footercitation{Elanjimattathil Vijayan \textit{et al.}, \textit{preprint} (2026)}
\preprintdate{\today}

\marginnote{Authors' preprint.\\ Version of \today.}

\title{Perceptive whole-body loco-manipulation in the wild}
\author{Aravind Elanjimattathil Vijayan\textsuperscript{1*}, Emilio Palma\textsuperscript{1}, Andrei
Cramariuc\textsuperscript{1}, Christian Gehring\textsuperscript{2}, Marco Hutter\textsuperscript{1}}
\affiliations{\textsuperscript{1}ETH Zurich, Switzerland. \textsuperscript{2}ANYbotics AG, Switzerland.}
\correspondence{\textsuperscript{*}Corresponding author. Email: earavind@ethz.ch}

\begin{document}

\maketitle

\begin{abstract}
  Legged manipulators have the promise to excel in unstructured environments, yet existing systems remain confined to flat ground, stationary tasks, or suffer from low precision. 
  We present a perceptive whole-body policy that unifies the capabilities of the best existing rough-terrain locomotion policies with precise task-space end-effector twist tracking.
  Precision is achieved through a combination of the following techniques: expressing manipulation references in a terrain-adaptive control frame, training with constant-twist trajectories via screw linear interpolation, and compensating for base motion in end-effector twist commands.
  By abstracting terrain traversal and dynamic coordination into a unified control interface, we expand the horizon of future task-level planners and foundation models to execute manipulation tasks anywhere in the wild.
  Our approach is validated through the execution of multiple high-level skills on rough terrain, from writing cursive text  while climbing outdoor stairs with a mean error of 4.9\,cm, throwing objects from rough ground at end-effector speeds of up to
  7.7\,m\,s$^{-1}$, and to reaching timed targets on wet stairs with a median error of 3.4\,cm.
  Under teleoperation, the same controller opened a high-torque industrial valve and pushed a 30\,kg package, demonstrating high-force capability and an understanding of environmental interactions.
  All the while, we maintain an average end-effector precision of 1.58\,cm and 0.91$^\circ$ on hardware.
  We show that our method applies equally well to quadruped robots with an arm and humanoid robots, and thus serves as a basis for moving these platforms to rough-terrain manipulation tasks.
\end{abstract}

\subsection*{Introduction}

Humans use their arms while walking over difficult ground without thinking about it: they can carry a tray
along a gravel path, open a valve at the top of a staircase, or throw a ball from uneven ground. Legged
robots have come close to human agility in locomotion, as learned controllers walk fast, robustly, and
perceptively through rough
terrain~\cite{lee2020learning,kumar2021rma,miki2022learning,rudin2022learning,hoeller2024anymal,li2025reinforcement,he2025attention,cheng2024extreme}.
However, manipulating the environment while traversing such terrain, which humans do with ease, has remained
an open problem. Legged manipulators, from quadrupeds equipped with an arm to humanoids, require this
capability for industrial inspection and maintenance~\cite{gehring2021anymal}, scientific
exploration~\cite{arm2023scientific}, and agile tasks that involve the whole
body~\cite{bellicoso2019alma,sleiman2023versatile,ma2025learning}, often on stairs, rubble, and steep slopes.

On rough terrain, perception is what makes learned locomotion controllers robust. Although terrain-aware foothold planning and hierarchical locomotion planners have been studied for perceptive locomotion, they lack the robustness that learned controllers have against sensor noise and unmodeled disturbances~\cite{jenelten2020percmodelbased}. Learned controllers that combine
proprioception with exteroception, from depth images~\cite{agarwal2023legged,cheng2024extreme} or terrain height
maps~\cite{miki2022learning,rudin2022learning,hoeller2024anymal,he2025attention}, adapt their footholds and posture
before reaching a step or an edge, while blind controllers that rely solely on
proprioception~\cite{lee2020learning,kumar2021rma} must first unintentionally hit an obstacle to perceive and adapt to
it~\cite{miki2022learning}.

Adding an arm makes coordination between the body and the arm the central problem, because the two are
dynamically coupled. Consider a robot that must reposition itself while keeping its end-effector stationary.
Although the end-effector target is fixed, every step the robot takes propagates through the kinematic chain
and degrades the end-effector tracking unless the body and the arm work together. In forceful tasks such
as turning heavy valves, the coupling acts in the opposite direction: large interaction forces at the
end-effector are observed as disturbances at the base, which it complies with, whereas coordinated body motions
can assist the arm in completing the task.

Three families of approaches address this coordination for quadrupedal robots.
\emph{Model-based whole-body controllers} coordinate the arm and legs by explicitly modeling the robot, its
contacts, and the environment~\cite{bellicoso2019alma,sleiman2023versatile}. However, they rely on
pre-modeled environments and offline motion planning, and they adapt only the continuous part of their plans
online~\cite{sleiman2023versatile}.
\emph{Hybrid control} approaches pair a model-based or inverse kinematics (IK)-based arm controller with a learned
locomotion controller~\cite{liu2025visual,ma2022combining,guo2026learning}, following hybrid designs for
locomotion~\cite{yang2022gaittransitions,da2021contactadaptive,jenelten2024dtc}. Since the arm is controlled
independently, the body can only counteract the predicted wrenches of the arm~\cite{ma2022combining} rather
than actively assisting it. The resulting motion of the base from these wrenches adversely affects the end-effector
tracking. These approaches are therefore limited to low-precision, non-forceful, or stationary manipulation.
\emph{Learned whole-body controllers} coordinate the body and the arm in a single policy trained with reinforcement
learning, for static~\cite{portela2025wholebody,qian2026qlimb} or simultaneous
loco-manipulation~\cite{portela2024learning,vijayan2025multicritic} on flat terrain.
However, purely proprioceptive control~\cite{fu2023deep,zhi2025learning,liu2025mlm,jin2026reinforcement}
cannot enable precise end-effector control during simultaneous loco-manipulation as the reactive stepping of
the robot heavily disturbs the end-effector task.

\begin{figure*}[tp]
  \centering
  \includegraphics[width=\textwidth]{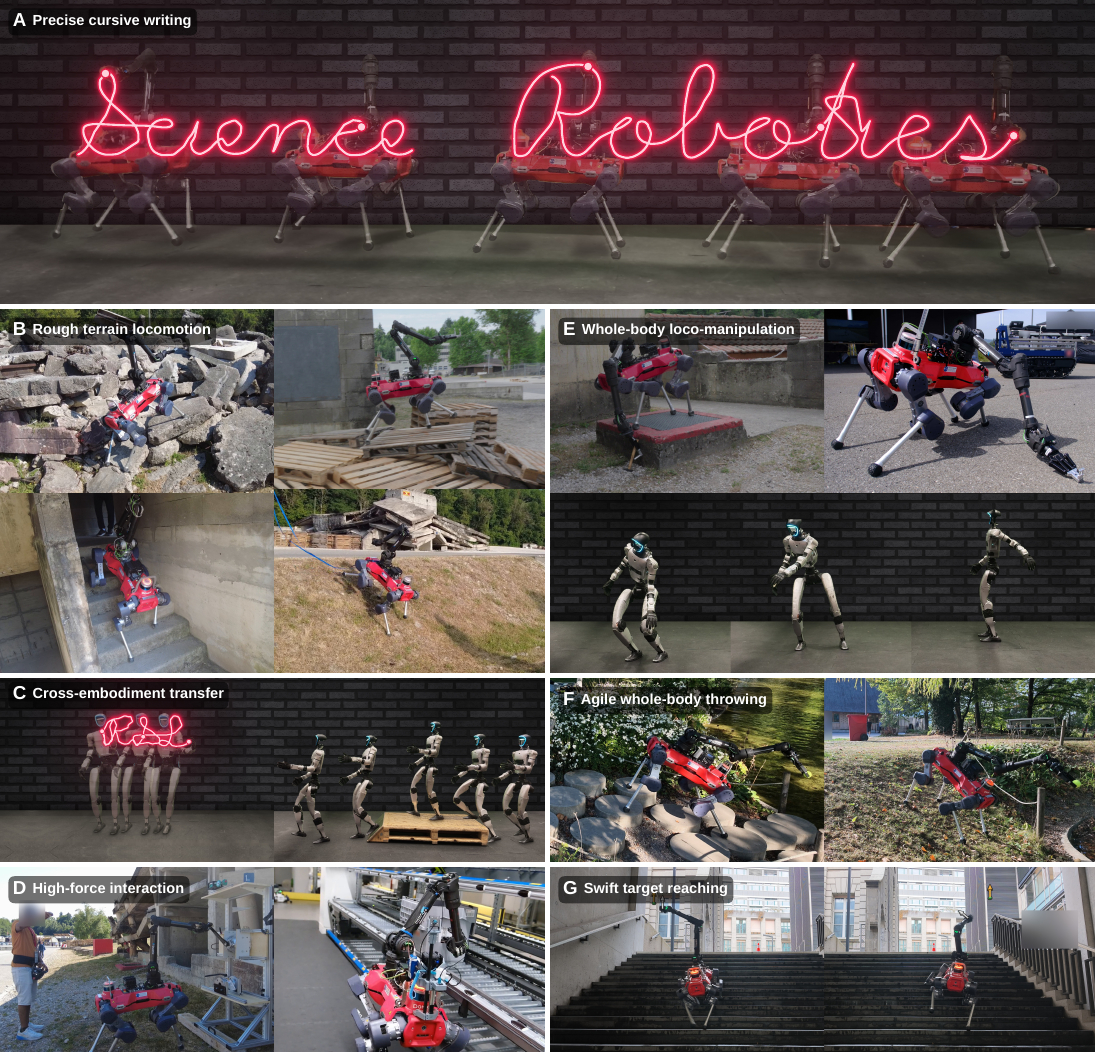}
  \caption{\textbf{Whole-body loco-manipulation in the wild.} (\textbf{B}) The controller was deployed during numerous outdoor experiments on the ALMA-D robot, demonstrating robust rough terrain locomotion over rubble, pallets, steep inclines, and stairs. (\textbf{E}) It extends ALMA's manipulation workspace, enabling it to reach down to pick up a hammer and to better reach the floor, and allows the G1 humanoid to perform whole-body reaching. (\textbf{D}) The controller successfully performed high-force reactive tasks by manipulating industrial lever valves requiring 30\,N\,m of torque and by pushing a 30\,kg package. High-level skills used the low-level controller during deployment to perform challenging tasks: (\textbf{F}) full-body throws at high end-effector speeds, (\textbf{G}) timed target reaching on slippery stairs, and (\textbf{A}) writing text while on rough terrain with a quadruped and (\textbf{C}) humanoid robot.}
  \label{fig:overview}
\end{figure*}

For humanoids, the most common learned whole-body controllers are motion-tracking
controllers~\cite{he2025omnih2o,fu2025humanplus,cheng2024expressive,luo2026sonic,liao2026beyondmimic}.
They imitate large human
motion-capture datasets and receive their commands from a teleoperator or from a higher-level motion
model~\cite{luo2026sonic,liao2026beyondmimic}. Their command is a whole-body reference motion that prescribes
the legs as well as the arms, so on rough terrain the
reference motion itself must fit the terrain.
Furthermore, their training data contains little terrain variability: SONIC excluded stair climbing
because the retargeted motions could not be executed~\cite{luo2026sonic}, and BeyondMimic was trained without uneven
ground~\cite{liao2026beyondmimic}. Neither has been shown on the stairs, steps, and steep slopes that perceptive
locomotion controllers traverse~\cite{miki2022learning,hoeller2024anymal,he2025attention}.
Imitation-based humanoid controllers have recently climbed stairs and crossed slopes and vegetation when trained on
human motions reconstructed together with the scene, but they are commanded only by a walking direction and act as
perceptive locomotion controllers, without commands for the arms~\cite{allshire2025visual}.

Developing a perceptive whole-body controller that enables precise manipulation concurrently with
rough-terrain locomotion remains an open challenge. Obtaining such a controller would allow high-level
policies to focus on task planning, abstracting away local terrain geometry, foothold selection, and
dynamic whole-body stabilization. This hierarchical decoupling of planning and execution~\cite{peng2017deeploco,merel2019npmp,fu2023deep,liu2025visual,ha2025umi,ji2022soccershooting,huang2023goalkeeper}
already underlies recent humanoid foundation models that command separately trained locomotion~\cite{wei2026psi0}
or whole-body~\cite{figure2026helix02} controllers. Compared to training end-to-end skill-specific policies, as
is typically done for dynamic loco-manipulation tasks such as throwing~\cite{ma2025accurate,fey2025bridging},
badminton~\cite{ma2025learning}, door opening~\cite{zhang2025learning,schwarke2023curiosity}, and object
pushing~\cite{dadiotis2025dynamic}, a hierarchical approach allows a single low-level controller to be reused
across diverse downstream tasks, rather than relearning whole-body coordination and terrain traversal from
scratch for every behavior.

Reusing a single controller across different tasks requires an interface that can accommodate the needs of every layer above it. High-level motion planners and skills generate trajectories parameterized over time, which low-level controllers must track. Similarly, teleoperation requires the robot's end-effector to move continuously under the operator's guidance, rather than simply moving toward fixed target poses. Some tasks, such as throwing an object, also require the end-effector to achieve a specific velocity at the moment of release. A goal-pose interface cannot capture these requirements, as it focuses on reaching and converging to a target pose rather than executing a desired motion. By representing motion through twists, the controller can track the desired motion at every instant. This turns the problem from sparse goal-reaching into dense motion tracking, allowing high-level controllers to continuously correct the robot's motion at each control step.

Our work introduces a whole-body controller that tracks two twist commands, a planar twist of the base
(forward and lateral velocity and yaw rate) and a spatial twist of the end-effector (linear and angular
velocity), providing a unified low-level interface for rough-terrain
loco-manipulation. Training such a controller presents several key challenges. The policy must incorporate
exteroception to traverse rough terrain, continuously adapt end-effector commands so they remain feasible on
unstructured ground, sample smooth trajectories across the workspace that avoid self-collisions with the
robot body, and compensate for base motion so that task-space tracking remains decoupled from the effects of
base motion.
We address these challenges through multiple advancements. First, we develop a perceptive whole-body
controller by providing the policy with latent features extracted from sampled terrain height scans, enabling
legged manipulators to traverse rough terrain. Second, we express the end-effector trajectories in a terrain-adaptive
control frame computed from a robot-centric height map~\cite{fankhauser2018probabilistic,miki2022learning}.
This frame anticipates the terrain ahead of the robot, allowing the targets to adapt consistently as the
robot traverses it. In contrast, frames that are invariant to the robot
height~\cite{liu2025visual,fu2023deep,portela2024learning} assume flat ground, so a target can end up inside
a step or out of reach as the robot climbs, and frames fitted to the measured foot
contacts~\cite{guo2026learning} follow the terrain only after the feet have stepped onto it. Third, we
generate end-effector reference trajectories using screw linear interpolation (ScLERP) on the special
Euclidean group $\mathrm{SE}(3)$~\cite{kavan2008geometric,sarker2020screw}, rather than interpolating the
position linearly and the orientation
separately~\cite{vijayan2025multicritic,liu2025visual,guo2026learning,qian2026qlimb}. The resulting helical
trajectories collide with the robot body several times less frequently at large angular separations
(Materials and Methods), while expanding the training distribution to include feasible motions across the
whole workspace. Fourth, we leverage the constant-twist property of ScLERP trajectories and compensate for the
base motion to generate smooth end-effector commands that enable the controller to learn precise end-effector
tracking during simultaneous loco-manipulation, even on rough terrain. Our approach commands the end-effector
with a twist rather than a goal pose. Whereas goal-pose tracking requires the end-effector to converge to and
stop at a specified target, twist commands can represent continuous end-effector motion throughout the
reachable workspace, turning it into a dense control problem rather than a sparse goal-reaching problem.

By unifying perceptive locomotion with whole-body manipulation into a single controller, our framework
establishes a versatile interface that abstracts terrain traversal away from task execution. With our
low-level controller handling stable rough-terrain locomotion, and body-arm coordination regardless of
terrain conditions, high-level skills and foundation models can execute tasks across any unstructured
environment while focusing strictly on high-level reasoning and task planning. We demonstrate this capability
by deploying the unmodified controller across behaviors ranging from delicate precision tasks and high-force
interactions under varying payloads to swift, dynamic maneuvers, driven interchangeably by learned skill
policies, proportional feedback, and human teleoperation. Furthermore, we show that the same framework
applies across different robot morphologies, including both a quadrupedal manipulator and a humanoid
(Fig.~\ref{fig:overview}C and Movie~1). Thus, a single perceptive whole-body controller can bridge the gap
between high-level reasoning and physical execution in the wild.

\subsection*{Results}
\begin{figure*}[tp]
  \centering
  \includegraphics[width=\textwidth,height=0.85\textheight,keepaspectratio]{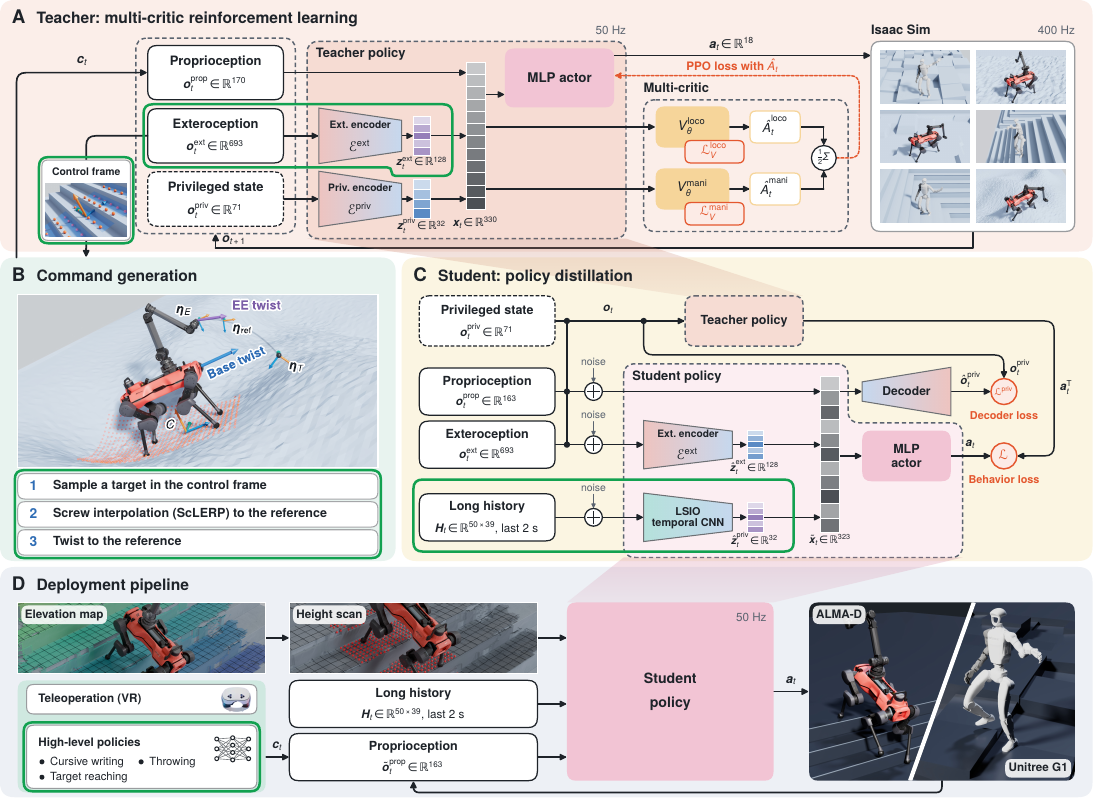}
  \caption{\textbf{Overview of the training and deployment pipeline.}
    (\textbf{A}) We train a teacher policy with multi-critic reinforcement learning on a curriculum of rough terrains. Encoders compress the exteroception and privileged observations into latents for the actor. Locomotion and manipulation critics estimate separate advantages, averaged in the Proximal Policy Optimization (PPO) update. The control frame, fitted to the height scan, drives the command generation. (\textbf{B}) The base receives a planar twist while an end-effector target $\boldsymbol{\eta}_T$ is sampled in the control frame $C$. Using screw linear interpolation (ScLERP), we generate a trajectory from the current end-effector pose $\boldsymbol{\eta}_E$ to the target pose. The intermediate reference poses $\boldsymbol{\eta}_{\mathrm{ref}}$ along this trajectory are tracked by following the commanded end-effector twist. (\textbf{C}) The frozen teacher is distilled into a student policy with noisy proprioceptive and exteroceptive observations and a 2\,s proprioceptive history, encoded by the temporal convolutional network of the long-short input-output (LSIO) encoder. (\textbf{D}) The student runs onboard the robot at 50\,Hz on proprioception and a robot-centric height map, commanded by a teleoperator or by learned high-level skills. Contributions are highlighted in green.}
  \label{fig:architecture}
\end{figure*}

We deployed the low-level controller in indoor, urban, and natural environments (Fig.~\ref{fig:overview} and Movie~1). Through hardware experiments on a quadruped robot with an arm (ALMA-D) and simulation experiments on ALMA-D and Unitree G1 humanoid, we demonstrated high-level task execution (Fig.~\ref{fig:overview}, A, C, F, and G) on various terrains, simultaneous loco-manipulation (Fig.~\ref{fig:overview}, A and G), high-force reactive loco-manipulation (Fig.~\ref{fig:overview}D), and pure rough-terrain locomotion (Fig.~\ref{fig:overview}B). We demonstrated that varying terrain conditions such as pallets, rubble, steep slopes up to 52$^\circ$, steep stairs with step height of up to 25\,cm, sand, gravel, and tall grass can be traversed while being robust to slippery surfaces and external disturbances (Supplementary Text), all without needing to switch controllers. We achieved mean end-effector position and orientation errors of 0.24\,cm and 0.61$^\circ$ on the humanoid and 0.38\,cm and 0.26$^\circ$ on ALMA-D in simulation (Supplementary Text). These results and applicability across embodiments are enabled by our training and deployment pipeline illustrated in Fig.~\ref{fig:architecture}).

\subsubsection*{Learned high-level skills on rough terrain}

If the low-level controller is a general manipulation interface, a high-level policy should be able to learn new skills on top without retraining. We tested this hypothesis with three skills that challenge the controller in different ways: cursive writing requires precise tracking of a continuous reference while compensating for footsteps, throwing requires end-effector motions at the limit of the arm, and target reaching requires optimizing coordination and stability while walking over wet stairs. For each skill, we trained a high-level policy with reinforcement learning in simulation on top of the frozen low-level controller, using only flat terrain. In contrast, we evaluated on stairs and rough outdoor terrain, which were thus out of distribution for the high-level policy (Materials and Methods). The skills vary in the extent to which they generate the command, ranging from a PD-controller-based correction during cursive writing to the full base and end-effector command in target reaching.

During \textbf{precise cursive writing}, the robot wrote cursive text in the air with its end-effector while walking along the text, on flat ground in the laboratory (Fig.~\ref{fig:overview}A) and while climbing outdoor stairs (Fig.~\ref{fig:simultaneous}, A and B, and Movie~1).
We convert phrases known only at runtime into a cursive end-effector trajectory defined in the world frame and track it using a proportional controller~(Materials and Methods). We train a high-level policy that corrects the end-effector command as the base follows a predefined feedforward reference velocity. The robot wrote different text sequences in cursive on hardware, with a mean end-effector position error of 2.4\,cm in the laboratory (11 texts) and 4.9\,cm while climbing outdoor stairs (12 texts). This experiment also highlights the joint coordination of future steps with arm motions, a transfer and coordination of actions that is happening implicitly in the learned controller.

\begin{figure*}[tp]
  \centering
  \includegraphics[width=\textwidth]{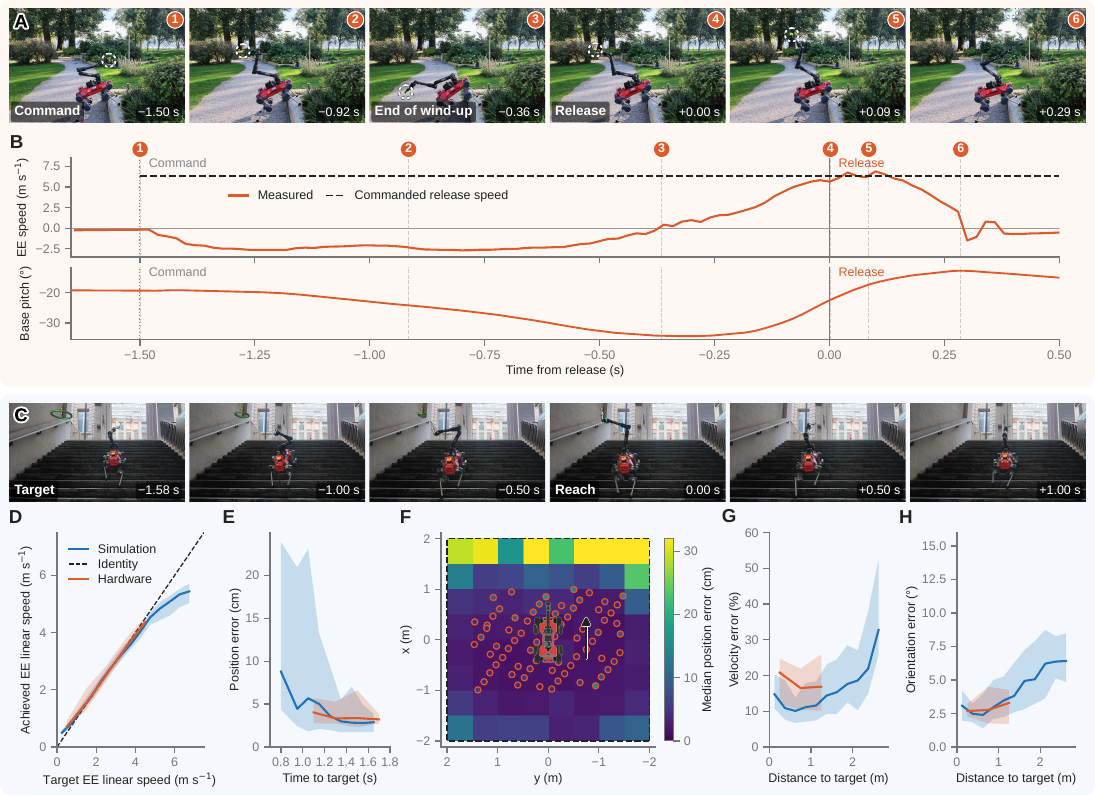}
  \caption{\textbf{Agile throwing on rough outdoor terrain and swift target reaching on stairs.} Numbers mark the relationship between snapshots and the plots. (\textbf{A}) The robot throws a ball while standing with its front legs on a wooden log at the edge of a gravel path with the ball marked using dotted circles. (\textbf{B}) The end-effector speed (top) as it reaches back and then accelerates forward to achieve the target velocity on release, and the base pitch (bottom). The base pitches back by about $15^\circ$ and propels forward to assist the throw, demonstrating agile and coordinated whole-body behavior. (\textbf{C}) Target reaching on slippery wet stairs, with the target position represented by a ring whose radius denotes the time left to reach the target, the orange arrow denotes the commanded velocity, and the white arrow denotes the end-effector face normal. (\textbf{D} to \textbf{H}) Target reaching on stairs in simulation (blue) and on hardware (orange, $n = 72$), with the median (lines) and interquartile range (bands) per bin: achieved versus target speed (\textbf{D}), position error versus time to target (\textbf{E}), position error per target location with hardware targets as circles (\textbf{F}), and velocity and orientation errors versus distance to target (\textbf{G} and \textbf{H}).}
  \label{fig:ep_timed}
\end{figure*}

During \textbf{agile throwing}, the standing robot threw an object so it lands at a commanded distance. As a task that requires agile whole-body motion, we trained a high-level skill that learns to command the required end-effector twist trajectory to execute the throw. In simulation, it reached the predicted landing point within 0.25\,m of the target for all 272 throws of a grid of commanded distances from 3 to 7\,m (Supplementary Text). On hardware, the robot threw 19 times on rough outdoor terrain, uneven stepping stones, a steep slope, etc., with achieved end-effector speeds of up to 7.7\,m\,s$^{-1}$ (Fig.~\ref{fig:ep_timed}, A and B, and movie~S1). For context, a specialized throwing policy on flat ground was commanded horizontal release velocities of up to 10\,m\,s$^{-1}$~\cite{ma2025accurate}. Although the skill commanded only the end-effector, our low-level controller independently pitched the base by about $15^\circ$ during the wind-up to achieve the highly agile motion required by the trajectory, and accelerated the arm with the whole body (Fig.~\ref{fig:ep_timed}B).

During \textbf{swift target reaching}, the robot traversed the terrain to reach a target end-effector pose and arrival velocity at a desired time. We trained a high-level skill to command base and end-effector velocities to achieve this simultaneous loco-manipulation task. Targets were drawn from simulated flight trajectories of a light incoming object, at commanded speeds of up to 7\,m\,s$^{-1}$. In simulation, the end-effector reached targets in a $4 \times 4$\,m area on stairs with a median position error of 3.4\,cm and reached 78\,\% of the targets on time (Fig.~\ref{fig:ep_timed}, D to H). We observed higher errors when the time to reach the target was short and for targets that were far
up the stairs (Fig.~\ref{fig:ep_timed}, E to H, and Supplementary Text). On flat terrain, the evaluations achieved a median position error of 1.1\,cm and a median velocity error of 8.3\,\% on the same targets, significantly outperforming the end-to-end policy~\cite{ma2025learning} trained for a similar task. On hardware, the robot reached 72 targets in an area of $2 \times 3$\,m on wet outdoor
stairs (Fig.~\ref{fig:ep_timed}C and movie~S1), with a median position error of 3.4\,cm (Supplementary Text).

The robot did not lose balance in any hardware experiment of the three skills. In all outdoor throws, the robot remained standing, even when the high-level policy commanded end-effector motions at the limit of the arm or during arm motions on slippery wet stairs. Together, these three skills show that the low-level controller is generic, enabling it to learn high-level skills to track references without specialized in-distribution training in complex environments.

\subsubsection*{Simultaneous loco-manipulation}
\begin{figure*}[tp]
  \centering
  \includegraphics[width=\textwidth,height=0.78\textheight,keepaspectratio]{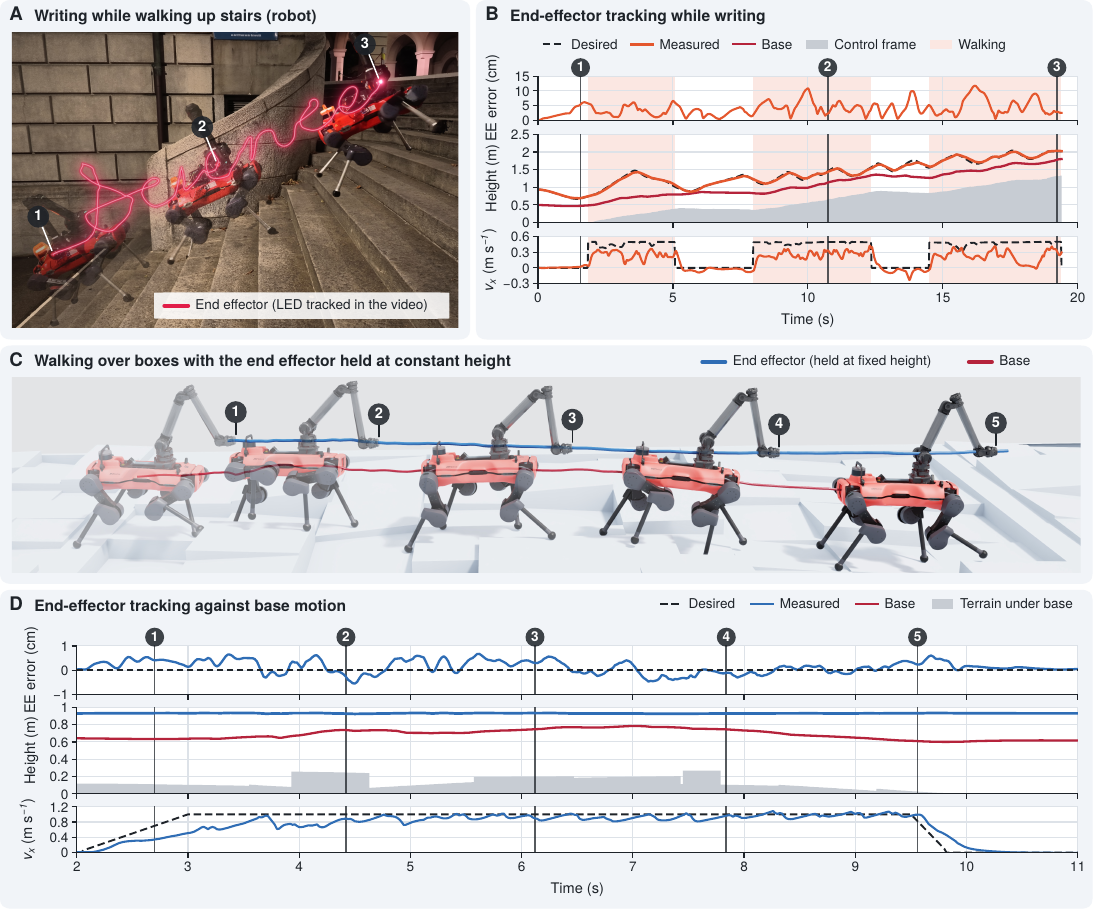}
  \caption{\textbf{End-effector tracking while walking: cursive writing on outdoor stairs and leveling in simulation.} Numbers mark the relationship between snapshots and the plots. (\textbf{A}) Time-lapse of the robot writing the word ``Science'' in cursive while climbing outdoor stairs.(\textbf{B}) End-effector position error, desired and measured end-effector heights above the base and the control frame, and commanded and measured forward base velocities during the experiment. Shaded intervals indicate walking phases. (\textbf{C}) Time-lapse in simulation of the robot walking over randomly placed boxes at a commanded forward velocity of 1\,m\,s$^{-1}$ while holding the end-effector target at a fixed height in the world frame. The end-effector path (blue) stays level while the base path (red) follows the terrain.(\textbf{D}) End-effector height error, desired and measured end-effector heights, measured base height and terrain elevation, and commanded and measured forward base velocities during terrain traversal.}
  \label{fig:simultaneous}
\end{figure*}

We commanded the robot in simulation to walk over randomly placed boxes at a forward velocity of 1\,m\,s$^{-1}$ while the end-effector target held a fixed height in the world frame (Fig.~\ref{fig:simultaneous}C). We observed that the base proactively adapted to approaching steps (Fig.~\ref{fig:simultaneous}D) and changed its height by up to 0.3\,m during traversal, whereas the end-effector remained unaffected by this motion. Because of our terrain-adaptive command formulation, the end-effector effectively decoupled from disturbances introduced by base motion, showing limited correlation as the robot traversed the terrain at high speed (Materials and Methods). Over 64 simulated trials, the end-effector height deviated from the target only by a mean of 0.29\,cm. Without the base-motion compensation of the commanded twist (Eq.~\ref{eq:twistrel}), the mean end-effector position error increased from 0.60\,cm to 1.61\,cm on the randomly placed boxes. A teacher policy trained without the compensation showed a mean end-effector orientation error of 1.36$^\circ$ instead of 0.23$^\circ$. In a further ablation, a teacher policy trained with end-effector targets represented in the base frame instead of the control frame showed approximately twice the position and height errors of our teacher policy. Detailed ablation results are provided in the Supplementary Text.

During \textbf{robot as a waiter}, we evaluated the low-level controller on hardware in a task sensitive to end-effector disturbances and showcasing everyday real-world challenges where simultaneous loco-manipulation on rough terrain can be useful. The robot base was teleoperated while the end-effector carried a tray with a loose plate, a croissant, and cutlery over unstructured outdoor terrain. A proportional controller generated end-effector twist commands that kept the tray level. Movie~1 shows the robot carrying the tray to its customer and delivering the items without dropping them, qualitatively demonstrating that the controller prevents locomotion disturbances from propagating to the manipulation task.

\subsubsection*{High-force loco-manipulation}

During \textbf{high-force industrial valve opening}, we tested force-reactive loco-manipulation on hardware as the controller was trained under a wide range of end-effector wrenches. The robot was commanded through virtual reality (VR) teleoperation to walk up a staircase to a lever-operated ball valve (Movie~1) of a type common in industrial plants (10FCTB-80A, KITZ Corporation, Chiba, Japan), which requires up to 30\,N\,m to turn (Fig.~\ref{fig:overview}D). Previous deployments using hybrid approaches could not reliably manipulate the valve as they re-step to maintain balance, whereas our whole-body controller opened the valve without additional steps. Hybrid approaches treat the high forces encountered during industrial valve manipulation as external disturbances. In contrast, our whole-body controller redistributes interaction forces through the legs, helping the arm manipulate the valve and enabling it to exert large end-effector wrenches without re-stepping. Avoiding additional steps prevents torso motion from degrading the robot's manipulability, which would otherwise require the robot to re-grasp the valve.

During \textbf{heavy object pushing}, the arm may reach its workspace limits before the task is completed. In this scenario, walking while pushing extends the effective manipulation workspace of the robot, unlike during valve manipulation where re-stepping was undesirable. We evaluated this capability by deploying the robot in a package-sorting facility. In qualitative experiments, our whole-body controller pushed a 30\,kg package through VR teleoperation, whereas the hybrid controller failed to complete this task (movie~S2).

\begin{figure*}[tp]
  \centering
  \includegraphics[width=\textwidth,height=0.78\textheight,keepaspectratio]{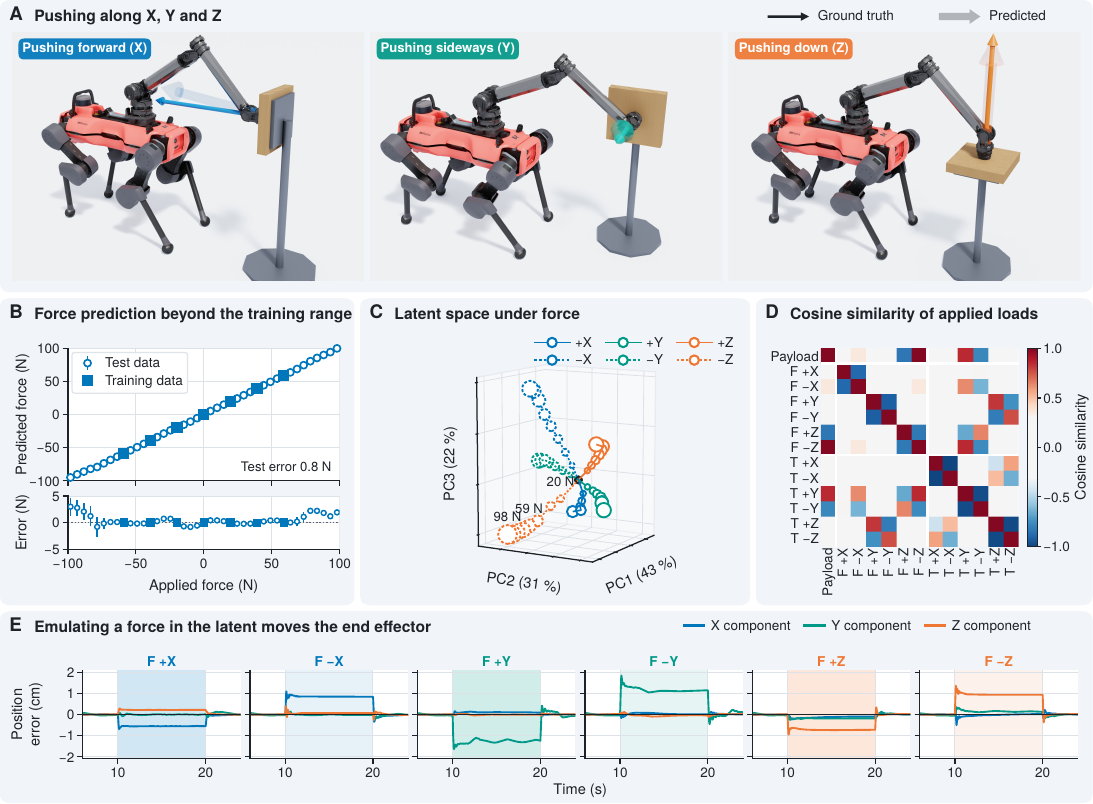}
  \caption{\textbf{Force representation in the latent space of the controller in simulation.} (\textbf{A}) The robot pushes against a plate along $X$, $Y$, and $Z$ axes. The solid arrows represent the measured contact force and the translucent arrows the force predicted by the linear probe. (\textbf{B}) Predicted versus applied force along the $X$ axis (top) and prediction error (bottom). Filled squares are the force levels used to fit the linear probe, while open circles represent unseen levels. Markers (bottom) are the mean and standard deviation over 32 samples per level. (\textbf{C}) First three principal components of the LSIO latent under forces along $\pm X$, $\pm Y$, and $\pm Z$, starting at the unloaded latent. Circles are the mean latent per force level (8 samples). Circle size represents the force, while the solid and dotted lines separate positive and negative directions. (\textbf{D}) Cosine similarity between the latent directions of end-effector payloads, external forces (labeled F), and external torques (labeled T) along each axis. Opposing loads shift the latent in opposite directions, and different axes are approximately orthogonal. (\textbf{E}) End-effector position error when the latent is shifted to emulate a 40-N external force along each axis, without a load.}
  \label{fig:force}
\end{figure*}

To understand how the controller senses interaction forces without a force sensor, we analyzed the student network in simulation, focusing on how the latent representation of the long-short input-output (LSIO) encoder, together with the decoder loss during student training, enables the controller to encode interaction forces. Specifically, we performed linear probing on the LSIO latent, which encodes the long-term proprioceptive history, to predict the end-effector force. We extracted these representations under discrete external force magnitudes of 0, 20, and 40\,N applied along each of the three world-frame axes (Fig.~\ref{fig:force}A), and trained a linear regressor with Tikhonov regularization to predict the end-effector force from them. To evaluate the generalization of the regressor, we ramped the external force along all three world-frame axes and evaluated the predicted forces (Fig.~\ref{fig:force}B). Although the controller was exposed to end-effector disturbances of only up to 40\,N during training, the latent representation (Fig.~\ref{fig:force}C) generalized to out-of-distribution force magnitudes of up to 100\,N. In an ablation study, we show that the LSIO encoder reduces the end-effector tracking error under added wrist masses beyond the training range, compared with a student that observes only the two most recent proprioceptive and action snapshots (Supplementary Text).

We further evaluated the regressor on a contact-rich task in which the robot was commanded to follow a target end-effector twist that drove the target pose into an object, resulting in sustained contact. The predicted force from the latent representation closely matches the measured interaction force in simulation (Fig.~\ref{fig:force}A and movie~S3). Plotting the first three principal components during this
task showed a clear separation of force magnitudes and directions in the latent space (Fig.~\ref{fig:force}C), and its cosine similarity showed opposite loads being encoded in opposite latent directions (Fig.~\ref{fig:force}D), indicating that our approach learns a structured latent representation that encodes interaction forces from the proprioceptive history.

Although the latent represents forces well, it does not show whether the controller utilizes this information. We measured the change in the LSIO latent representation under a 40\,N external force and added it to the latent representation of the robot, emulating the application of a fake external force. The end-effector shifted opposite to the emulated force and returned to its original position once the latent offset was removed (Fig.~\ref{fig:force}E), indicating that the controller uses the encoded interaction forces to generate its actions.

\subsubsection*{Static loco-manipulation} To evaluate the manipulation capabilities of the low-level controller in isolation, we tested static loco-manipulation in simulation (5000 samples per experiment) and on ALMA-D (30 samples per experiment). We evaluated goal-pose tracking by commanding the end-effector to randomly sampled goal poses across the reachable workspace and measuring the resulting position and orientation errors. Across the reachable workspace, the low-level controller reached the goal poses on hardware with mean position and orientation errors of 1.39\,cm and 0.76$^\circ$, respectively.

\begin{figure*}[tp]
  \centering
  \includegraphics[width=\textwidth,height=0.78\textheight,keepaspectratio]{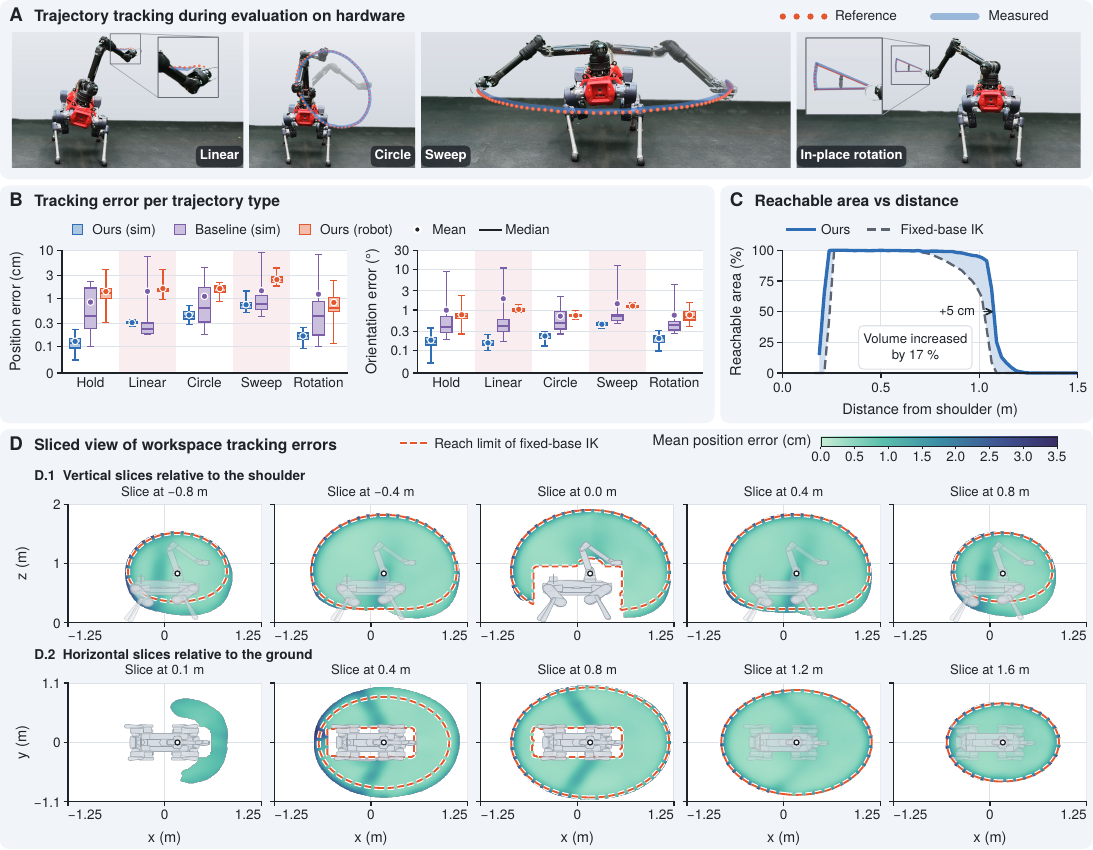}
  \caption{\textbf{Static loco-manipulation: trajectory tracking and reachable workspace.}
    (\textbf{A}) Linear, circular, sweep, and in-place rotation trajectories on the robot with reference (dots) and measured (lines) end-effector paths. (\textbf{B}) End-effector position and orientation errors for the hold, linear, circular, sweep, and rotation references (30 per type), for our controller in simulation and on the robot, and for the flat-terrain multi-critic baseline of~\cite{vijayan2025multicritic} in simulation. Plot elements: box (first to third quartile), line (median), whiskers (minimum and maximum), dot (mean). (\textbf{C}) Share of each 2.5-cm spherical shell around the shoulder in which the end-effector reaches its goal within 3\,cm, for our controller and for inverse kinematics (IK) of the arm with the base fixed at its nominal stance. Whole-body motion extends the reach by approximately 5\,cm and the reachable volume by 17\,\%. (\textbf{D}) Mean end-effector position error in the workspace reachable by our controller, in vertical slices at lateral offsets from the shoulder (D.1) and horizontal slices at heights above the ground (D.2). The dashed lines represent the reach limit of fixed-base IK.}
  \label{fig:static}
\end{figure*}

A key advantage of whole-body loco-manipulation over fixed-base manipulation is its ability to expand the reachable workspace by leveraging base motion to assist the arm. We quantified this gain by comparing the volume reachable by the controller, $V_{\mathrm{wb}}$, with the volume reachable by the arm alone with the base fixed at its nominal stance, $V_{\mathrm{fb}}$, by computing the relative increase $\Delta V = (V_{\mathrm{wb}} - V_{\mathrm{fb}})/V_{\mathrm{fb}}$. Whole-body motion increased the reachable workspace volume by 17\,\% (Fig.~\ref{fig:static}, C and D): the robot pitched, rolled, and raised its base to reach locations that the arm alone could not reach.

To evaluate trajectory tracking, we commanded four families of reference trajectories, all expressed in the
control frame $C$ (Fig.~\ref{fig:static}A and Supplementary Text). In simulation, our controller achieved mean position and orientation errors of 0.38\,cm and 0.26$^\circ$ on ALMA-D and 0.24\,cm and 0.61$^\circ$ on the Unitree G1 humanoid (Fig.~S1 and Table~S13). We compared simulation errors with those measured on the robot using a motion-capture system. Across the five reference types, including holding, our controller achieved mean position and orientation errors of 1.58\,cm and 0.91$^\circ$ on the real robot, outperforming the baseline~\cite{vijayan2025multicritic}, which was trained on flat terrain (Fig.~\ref{fig:static}B). We attribute this improvement to sampling the reference trajectories with ScLERP in $\mathrm{SE}(3)$ and computing the twist commands with the $\mathrm{SE}(3)$ logarithmic map (Supplementary Text). For fixed endpoint poses and a linearly advancing interpolation parameter, ScLERP generates a constant-twist motion in SE(3), coupling translation and rotation along a screw trajectory. In contrast, LERP + SLERP interpolates position and orientation independently, resulting in individually constant translational and angular velocities in the interpolation frame, but generally not with a constant rigid-body twist. Thus, the key advantage of ScLERP lies in its ability to preserve the coupled nature of rigid-body motion, producing a unified screw trajectory rather than independent translational and rotational paths. We evaluated 72 million trajectories sampled within the arm's operational workspace and observed that performing ScLERP on references requiring large angular motions leads to trajectories that collide 4 times less often with the robot base in comparison to interpolating position (LERP) and orientation (SLERP) separately (Fig.~\ref{fig:command}B). In an ablation study, we show that a teacher policy trained with LERP + SLERP references tracks the end-effector orientation with higher errors throughout training compared to ScLERP (Supplementary Text).

\subsection*{Discussion}
Our work extends the operational paradigm of legged manipulators to perform agile, dynamic, and precise loco-manipulation that requires whole-body coordination on challenging unstructured terrain. We unify exteroceptive locomotion and end-effector twist tracking into a single perceptive whole-body controller through multi-critic reinforcement learning, allowing legged manipulators to traverse challenging conditions ranging from steep inclines, high steps, and steep stairs, and perform manipulation anywhere in the wild. Compared to blind learned whole-body controllers~\cite{portela2024learning,zhi2025learning}, which react only after foot impact, our controller anticipates approaching terrain while tracking end-effector trajectories. To ensure high-quality end-effector trajectories that are feasible during training, we introduce a terrain-adaptive control frame that lets task trajectories move and adapt with the terrain. To ensure that trajectories can be sampled throughout the workspace while avoiding self-collisions, we perform screw linear interpolation (ScLERP) on the special Euclidean group $\mathrm{SE}(3)$. This significantly reduces body self-collisions and improves tracking precision compared to decoupled linear-angular interpolation~\cite{vijayan2025multicritic}. To enable the controller to learn to decouple base locomotion from end-effector task, we use the constant-twist command obtained through screw motion and account for the base motion to generate smooth end-effector commands that enable the controller to learn precise end-effector tracking during simultaneous loco-manipulation. While humanoid whole-body motion trackers~\cite{luo2026sonic,liao2026beyondmimic} require kinodynamic reference motions explicitly fitted to the terrain geometry, our low-level controller enables high-level policies to plan in task space agnostic to the terrain. To demonstrate the diversity of tasks that can be performed with our controller, we trained high-level skills that require precise tracking of continuous references while walking, agile whole-body coordination, and robustness to highly dynamic movements independent of the terrain conditions, used the controller with proportional feedback and teleoperated control to perform a variety of tasks involving forceful interactions, and task space end-effector control.

On hardware, we demonstrate the controller's ability to perform precise loco-manipulation independent of the
terrain by performing cursive writing in indoor and outdoor environments, with a mean end-effector position error of 2.4\,cm in the laboratory and 4.9\,cm while climbing outdoor stairs, showcasing that the low-level
controller handles stable rough-terrain locomotion and body-arm coordination, while the high-level policy is
unaware of the terrain and focuses only on defining the end-effector trajectory. We demonstrated robust
loco-manipulation on rough terrain that requires swift body and end-effector motions to reach targets at
precise timing on slippery wet stairs through high-level skills. We demonstrated the ability of the
controller to perform tasks that require agile whole-body coordination by throwing on rough outdoor
terrain, achieving end-effector speeds of up to 7.7\,m\,s$^{-1}$. We teleoperated the robot with a
proportional feedback law that keeps the end-effector level to carry a tray of objects across outdoor
terrain, demonstrating that the controller can decouple base disturbances from end-effector task execution.
Prior hybrid controllers~\cite{ma2022combining,liu2025visual} separate arm kinematics from locomotion,
treating interaction wrenches at the end-effector as base disturbances. Under large loads, this separation
forces the base into reactive stepping that degrades arm manipulability. In contrast, we demonstrated that
the whole-body coordination enables high force-reactive interactions by manipulating heavy industrial valves
requiring up to 30\,N\,m torque. The assistive whole-body motion demonstrates that we can perform tasks that
may exceed the maximum torque limit of the arm which shows that we can extend the capability of a whole-body
platform without any hardware modifications. Given that humanoid platforms have higher degrees of freedom,
the ability to perform whole-body force assistive motions can lead to even bigger gains.

\subsubsection*{Limitations and Future Work}

Our low-level controller offers an intuitive interface through base velocity and end-effector twist commands,
abstracting away the complexity of rough terrain locomotion and whole-body coordination. This decoupling
allows high-level learned skills, task planners, and foundation models to focus entirely on semantic task
decomposition and high-level reasoning across unstructured environments. While the availability of large scale
human demonstration datasets has enabled synthesizing motions and learning whole-body policies for humanoid
robots through imitation learning, they struggle to generalize to unstructured environments. Rather than
replacing these approaches, a combined imitation learning and reinforcement learning pipeline, in which human
demonstrations guide task-level behavior while our controller ensures rough-terrain traversal and whole-body
coordinated task execution, can push the boundaries of legged manipulation. Alternatively, our controller
could be utilized to gather large simulation data for desirable behaviors on rough terrain, augmenting
imitation learning datasets allowing fine-tuning of motion tracking controllers~\cite{luo2026sonic} for
applications on rough terrain.
The performance of high-level skills is still limited to the capabilities of the low-level controller. Although our
controller can traverse a wide range of unstructured terrain, it cannot handle scenarios involving negative
obstacles, such as gaps and high stepping stones. For specialized
behaviors that require explicit contact placement, such as traversing discrete stepping stones, residual
policies~\cite{johannink2019residual} can be used to perform localized joint-level corrections on top of our
proposed low-level controller, allowing fast adaptation to new tasks. The abstraction of low-level control
through twist commands limits the ability to control individual joints, which may be desirable for some
tasks. The aforementioned residual approach can also be applied here to enable fine-grained joint control,
while the low-level policy ensures stability.

The low-level policy executes at 50\,Hz within a simulation stepped at 400\,Hz. While 50\,Hz is well-suited
for continuous
trajectory tracking, it cannot reject high-frequency impact transients that occur within a single control
step. In disturbance-sensitive operations—such as our robot as a waiter experiment, where unmodeled foot-strike shocks
risk rattling loose items on a tray—or in tasks with hard contact impacts, the controller cannot actively
dampen vibrations faster than its 20\,ms loop. The learned whole-body controllers of legged manipulators~\cite{fu2023deep,ha2025umi,portela2025wholebody}
and humanoids~\cite{he2025omnih2o,luo2026sonic,liao2026beyondmimic} also run at 50\,Hz and rely on
motor-level proportional-derivative (PD) loops for inter-step feedback. Actively rejecting high-frequency impact
transients therefore requires bridging this bandwidth gap, either by training high-rate (400\,Hz) residual joint controllers~\cite{ma2025accurate} for contact
phases or by explicitly incorporating impact-mitigation dynamics and contact-time
optimization into the training objective.

Although our controller implicitly understands the interaction forces, it is not a force controller. As
our latent probing experiments reveal, the policy encodes external wrenches from proprioceptive
history, generalizing up to 100\,N from training disturbances of only 40\,N, and leveraging this representation
to control its end-effector. While a proportional-derivative feedback law could use the end-effector twist
command to exert interaction forces, the controller is limited to force-reactive behaviors and cannot
anticipate and re-position itself to exert an explicit target wrench.
This restricts its direct application in fine-grain manipulation, precise forceful manipulation, and
contact-rich manipulation tasks. Future work could explore commanding end-effector wrenches directly and
leveraging the latent force representation to learn a force-aware controller that can perform safe
interactions with the environment without requiring explicit force-torque sensors.

As foundation models continue to advance in semantic and spatial reasoning, their physical utility has
remained largely restricted~\cite{bjorck2025gr00t,wei2026psi0,figure2026helix02}. Recent
works~\cite{wei2026psi0} explore hierarchical approaches to enable foundation models to control legged
manipulators through low-level policies, but they remain confined to structured, and controlled indoor
environments. A perceptive, high force-reactive controller that enables stable locomotion across unstructured
terrain and performs terrain agnostic and simultaneous coordinated whole-body loco-manipulation provides the
physical foundation necessary to bring generalist legged manipulation out into the wild.

\subsection*{Materials and Methods}
In this section, we present the two-stage pipeline that trains this perceptive whole-body loco-manipulation
controller, summarized from training to deployment in Fig.~\ref{fig:architecture}. In the first stage, a
teacher policy is trained with multi-critic~\cite{vijayan2025multicritic} actor-critic reinforcement
learning, in which separate critics estimate the values of the locomotion and manipulation tasks. The actor
and the critics observe the same noiseless observations, which include privileged information available only
in simulation. To enable locomotion in unstructured environments, the policy observations also include
exteroceptive information. To synthesize manipulation behaviors while the robot learns to traverse
unstructured terrain, we generate terrain-adaptive manipulation goals. Furthermore, to enable precise and
compliant loco-manipulation, we use a twist-based command representation, which defines manipulation as a
dense and continuous task instead of a discrete goal-reaching task. In the second stage, the teacher policy
is distilled into a student policy without access to privileged information, so that it can be deployed on
the real robot (Fig.~\ref{fig:architecture}D). To enhance sim-to-real transfer, we employ a long-short
input-output~(LSIO) encoder architecture.

\subsubsection*{Training environment and the robotic platform}
We deploy the low-level controller on ALMA-D~\cite{bellicoso2019alma}, an 18-degree-of-freedom (DoF) legged
manipulator combining the 12-DoF ANYmal~D robot~\cite{hutter2016anymal} with the 6-DoF Duatic DynaArm
manipulator arm. ANYmal~D is actuated by series elastic actuators which are modeled in simulation using a
learned actuator model~\cite{hwangbo2019learning}. We control the DynaArm actuators using
proportional-derivative (PD) controllers and identified the parameters using PACE~\cite{bjelonic2026towards}
(Supplementary Text).

\subsubsection*{Problem formulation}

Because a robot can only measure a subset of the state $\mathbf{s}_t \in \mathcal{S}$ of the environment,
denoted as the observation $\mathbf{o}_t \in \mathcal{O}$, the robot's interaction with the environment
is modeled as a partially observable Markov decision process~(POMDP)~$(\mathcal{S}, \mathcal{A}, \mathcal{O},
\mathcal{T}, \mathcal{R}, \gamma)$, where $\mathcal{A}$ is the action space, $\mathcal{T}: \mathcal{S} \times
\mathcal{A} \times \mathcal{S} \rightarrow [0, 1]$ is the transition probability distribution, $\mathcal{R}:
\mathcal{S} \times \mathcal{A} \rightarrow \mathbb{R}$ is the reward function and $\gamma$ is the discount
factor~\cite{schulman2017proximal}. We formulate the task as a reinforcement learning (RL) problem where the
objective is to
learn a policy
$\pi_\theta: \mathcal{O} \times \mathcal{A} \rightarrow [0, 1]$ with parameters $\theta$ that maximizes the
expected discounted return over the episode horizon $T$.

The policy acts at a control step of $\Delta t_c = 0.02$\,s (50\,Hz). The teacher observation
$\mathbf{o}_t = (\mathbf{o}^{\mathrm{prop}}_t, \mathbf{o}^{\mathrm{ext}}_t, \mathbf{o}^{\mathrm{priv}}_t) \in
\mathbb{R}^{170} \times \mathbb{R}^{693} \times \mathbb{R}^{71}$ consists of proprioceptive,
exteroceptive, and privileged observations.
The action $\mathbf{a}_t =
(\mathbf{a}^{\mathrm{leg}}_t, \mathbf{a}^{\mathrm{arm}}_t) \in \mathbb{R}^{12} \times \mathbb{R}^6 = \mathbb{R}^{18}$
sets the joint-position targets that are tracked at 400\,Hz (Supplementary Text).

\subsubsection*{Command generation}
We define the command vector such that the robot torso and end-effector are commanded separately.
Specifically, the torso is commanded with a planar twist relative to itself $\mathbf{c}^{\mathrm{base}}_t =
(v^{\mathrm{cmd}}_x, v^{\mathrm{cmd}}_y, \omega^{\mathrm{cmd}}_z)$. We randomly resample this command during
training (Supplementary Text). We command the end-effector with a 6D twist vector representing its desired
end-effector linear and angular velocities relative to the base frame~\cite{vijayan2025multicritic}. A
twist-based representation for the end-effector command formulates the manipulation objective as a dense,
continuous task. In this section, we describe the workspace used for sampling end-effector commands, the
reference frame defined to compute end-effector targets while accounting for terrain geometry, how
trajectories are interpolated during training, and how the end-effector twist is computed from the
interpolated trajectory (Fig.~\ref{fig:architecture}B).

\begin{figure*}[tp]
  \centering
  \includegraphics[width=\textwidth]{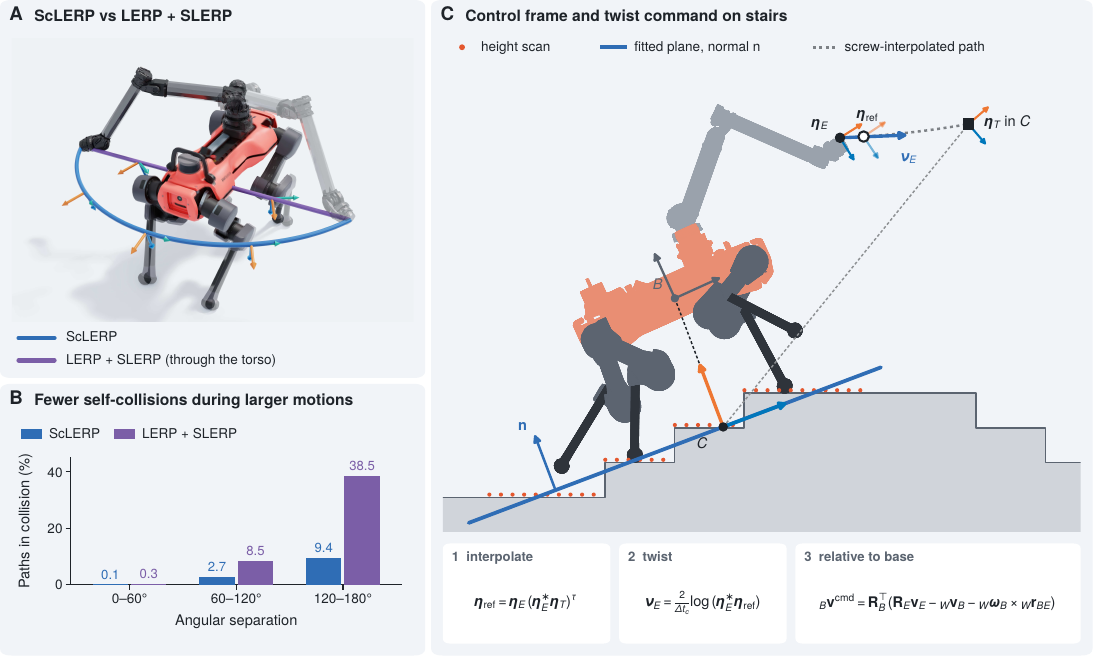}
  \caption{\textbf{End-effector command generation using screw interpolation (ScLERP) in a terrain-adaptive control
    frame.}
    (\textbf{A}) Comparison of end-effector trajectories generated by screw linear interpolation (ScLERP) and linear and
    spherical linear interpolation (LERP+SLERP). ScLERP produces smoother trajectories that are less prone to
    self-collision, while LERP+SLERP can generate trajectories that pass through the torso, as illustrated.
    (\textbf{B}) Percentage of trajectories resulting in self-collision as a function of angular separation, evaluated
    over 72 million trajectories randomly sampled within the arm's operational workspace. ScLERP produces up to four
    times fewer self-colliding trajectories at large angular separations, substantially improving the quality of
    sampled trajectories.
    (\textbf{C}) The ScLERP trajectory is represented in a terrain-adaptive control frame ($C$), computed from the
    terrain scan, enabling the same trajectory to be executed across different terrain conditions. The end-effector
    twist command is computed relative to the interpolated reference, with the base's linear and angular velocity
    components in the world frame removed before expressing the command relative to the base. This allows the controller
  to compensate for base disturbances while executing the manipulation task.}
  \label{fig:command}
\end{figure*}

\paragraph*{End-effector workspace}
The end-effector targets $\boldsymbol{\eta}_T$ are periodically resampled
from a sphere of radius 1\,m centered at the shoulder joint, excluding two regions: (i) the cone of half-angle
$\pi/4$ along its negative $z$ axis and (ii) a cuboid enclosing the torso and legs. Sampled targets are therefore
unlikely to be in self-collision while spanning the space all around the robot. To keep the target orientation
reachable, we align it with the vector from the robot base to the sampled target position and perturb it by random
offsets about the roll, pitch, and yaw axes (Supplementary Text).

\paragraph*{Terrain-adaptive target reference frame}
End-effector targets on rough terrain must follow the terrain as the robot moves, without inheriting the
gait-induced roll and pitch of the base. We therefore
define a terrain-adaptive reference frame, termed the control frame $C$, from the robot-centric height map
(Fig.~\ref{fig:command}C).
The control frame is anchored to the base and aligned with its heading,
yet its origin is independent of the robot height and its tilt follows the local terrain geometry. Expressing
the end-effector
targets in $C$ ensures that the targets remain reachable while the robot traverses rough terrain under
arbitrary base velocity commands $\mathbf{c}^{\mathrm{base}}_t$.

We fit a plane to the points $\{\mathbf{p}_i\}_{i=1}^{M}$ of the height map, expressed in the inertial
frame $W$, by computing their direction of least variance. With the centroid $\bar{\mathbf{p}} =
\frac{1}{M}\sum_{i=1}^{M}\mathbf{p}_i$, the covariance matrix of the points is
\begin{equation}
  \boldsymbol{\Sigma} = \frac{1}{M}\sum_{i=1}^{M} \big(\mathbf{p}_i - \bar{\mathbf{p}}\big)
  \big(\mathbf{p}_i - \bar{\mathbf{p}}\big)^{\top}.
  \label{eq:planefit}
\end{equation}
The eigenvector of $\boldsymbol{\Sigma}$ associated with its smallest eigenvalue is perpendicular to the
best-fit plane and defines the raw terrain normal $\mathbf{n}^{\mathrm{raw}}_t$. To handle noise in the
height measurements, we smooth the normal with an exponential moving average and renormalize it,
\begin{equation}
  \bar{\mathbf{n}}_t = \beta\,\mathbf{n}^{\mathrm{raw}}_t + (1 - \beta)\,\bar{\mathbf{n}}_{t-1},
  \qquad
  \mathbf{n}_t = \frac{\bar{\mathbf{n}}_t}{\lVert \bar{\mathbf{n}}_t \rVert},
  \label{eq:normalema}
\end{equation}
where $\beta \in (0, 1]$ is the smoothing factor (Supplementary Text).

The control frame inherits its roll $\varphi$ and pitch $\vartheta$ from the smoothed normal $\mathbf{n}_t$
and its yaw $\psi$ from the base heading. Its orientation is $\mathbf{R}_C =
\mathbf{R}_z(\psi)\,\mathbf{R}_y(\vartheta)\,\mathbf{R}_x(\varphi)$, such that the $z$-axis of $C$
is aligned with $\mathbf{n}_t$ and its $x$-axis is the projection of the base heading onto the fitted
plane. Finally, the origin of $C$ is the orthogonal projection of the base position $\mathbf{p}_B$
onto the plane
through $\bar{\mathbf{p}}$ with normal $\mathbf{n}_t$,
\begin{equation}
  \mathbf{p}_C = \mathbf{p}_B - \big((\mathbf{p}_B - \bar{\mathbf{p}})^{\top}
  \mathbf{n}_t\big)\,\mathbf{n}_t.
  \label{eq:frameorigin}
\end{equation}
The heading and origin are recomputed from the current state at every control step. Consequently, the
tilt of the control frame is smoothed, whereas its height and yaw follow the robot without any lag introduced
by the terrain filtering. The end-effector target is stored relative to the control frame $C$ whenever a new
target is resampled. At every control step, we re-compute the control frame given the current terrain and
state information. The stored target is transformed back to the base frame at every step using the newly
computed transform, ensuring that the target moves with the robot and adapts to the terrain, so that the
distribution of end-effector targets remains independent of the terrain in the training environment.

\paragraph*{Screw interpolation for end-effector trajectory generation}
The above method ensures that the diverse set of feasible end-effector targets remain reachable and feasible
as the robot traverses the terrain. To leverage the benefits of a dense twist based representation, we
compute a trajectory from the current end-effector pose to the sampled target pose. However, interpolating
the linear and angular components separately, with linear interpolation and spherical linear interpolation
(SLERP), respectively, often produces trajectories that are infeasible and lead to self-collision. For
example, a trajectory between poses on opposite sides of the robot can pass through the torso
(Fig.~\ref{fig:command}A). Such trajectories are poor quality and prevent the workspace from spanning the
entire reachable space of the robot. To address this issue, we compute interpolated trajectories using screw
interpolation~\cite{kavan2008geometric,sarker2020screw}. Screw interpolation computes a constant twist path
between two poses in $\mathrm{SE}(3)$ by interpolating along a screw axis. This method has two advantages.
First, it makes feasible trajectories that avoid self-collision more likely (Fig.~\ref{fig:command}B).
Second, it generates constant-twist trajectories, which enable learning smooth and continuous manipulation. %

We represent screw motion using dual quaternion so that screw interpolation between current and target
poses is computationally efficient. A dual quaternion $\boldsymbol{\eta}$ is a pair of quaternions, the real
part $\boldsymbol{\zeta}_r = (w_r, \mathbf{v}_r)$ and the dual part $\boldsymbol{\zeta}_d = (w_d,
\mathbf{v}_d)$, combined as $\boldsymbol{\eta} = \boldsymbol{\zeta}_r + \epsilon\,\boldsymbol{\zeta}_d$
with a dual unit $\epsilon$ that satisfies $\epsilon^2 = 0$ and $\epsilon \neq 0$, where $w_r, w_d \in
\mathbb{R}$ and $\mathbf{v}_r, \mathbf{v}_d \in \mathbb{R}^3$.

For a rigid body $E$ with pose in motion $\boldsymbol{\eta}(t)$, the product
$\boldsymbol{\eta}^{*}\dot{\boldsymbol{\eta}}$ represents the
rate of displacement away from the current pose, expressed in the body frame. Since
$\boldsymbol{\eta}^{*}\boldsymbol{\eta} = 1$, both its quaternion parts are pure, and we define the body
twist as the dual vector $\boldsymbol{\nu}_E = 2\,\boldsymbol{\eta}^{*}\dot{\boldsymbol{\eta}}$. A screw motion
is a motion with constant body twist. Therefore, $\dot{\boldsymbol{\eta}} = \tfrac{1}{2}\,\boldsymbol{\eta}\,
\boldsymbol{\nu}_E$ is a linear equation with a fixed coefficient, whose solution is
\begin{equation}
  \boldsymbol{\eta}(t) = \boldsymbol{\eta}(0)\,\exp\!\Big(\tfrac{t}{2}\,\boldsymbol{\nu}_E\Big).
  \label{eq:dqexp}
\end{equation}

Given the current end-effector pose $\boldsymbol{\eta}_E$ and the target pose $\boldsymbol{\eta}_T$
to be reached after a duration $T_{\mathrm{s}}$, the intermediate pose at the normalized time
$\tau \in [0, 1]$ is computed as
\begin{equation}
  \boldsymbol{\eta}(\tau) =
  \boldsymbol{\eta}_E\,\big(\boldsymbol{\eta}_E^{*}\,\boldsymbol{\eta}_T\big)^{\tau} =
  \boldsymbol{\eta}_E\Delta\boldsymbol{\eta}^{\tau},
  \label{eq:sclerp}
\end{equation}
where the interpolation parameter $\tau$ advances linearly at every control step $\Delta t_c$. Since
$\Delta\boldsymbol{\eta} = \exp\!\big(\tfrac{1}{2}\boldsymbol{\nu}_{ET}\big)$, where $\boldsymbol{\nu}_{ET}$ is the
constant twist of the screw motion from $\boldsymbol{\eta}_E$ to $\boldsymbol{\eta}_T$, exponentiating
the pose error to compute the intermediate pose at any $\tau$ is equivalent to scaling the screw
parameters by $\tau$,
\begin{equation}
  \boldsymbol{\eta}(\tau) = \boldsymbol{\eta}_E\,
  \exp\!\Big(\tfrac{1}{2}\tau\,\boldsymbol{\nu}_{ET}\Big).
  \label{eq:sclerp_error}
\end{equation}

At every control step $\Delta t_c$, we advance the interpolation parameter, computing the intermediate pose
$\boldsymbol{\eta}_\mathrm{ref}$ along the trajectory (Fig.~\ref{fig:command}C). We compute the desired
end-effector twist in the body frame $E$ as
\begin{equation}
  \boldsymbol{\nu}_E = \frac{2}{\Delta
  t_c}\,\log\!\big(\boldsymbol{\eta}_E^{*}\,\boldsymbol{\eta}_\mathrm{ref}\big) \in \mathbb{R}^6 .
  \label{eq:twistlog}
\end{equation}

We transform the end-effector twist $\boldsymbol{\nu}_E$ to the inertial frame $W$ and remove the
contributions of the base twist. By the transport theorem, a point rigidly attached to the base at the
end-effector position moves at ${}_{W}\mathbf{v}_B + {}_{W}\boldsymbol{\omega}_{B} \times
{}_{W}\mathbf{r}_{BE}$, where ${}_{W}\mathbf{v}_B$ and ${}_{W}\boldsymbol{\omega}_B$ are the linear and angular
velocities of the base in $W$ and ${}_{W}\mathbf{r}_{BE}$ is the position of the end-effector relative to the base in
$W$. A left subscript names the frame in which a vector is expressed. Without one, the velocity of a body is
expressed in the frame of that body, and positions are expressed in $W$. Here, the cross product is
the velocity that the base rotation induces at the end-effector.
Subtracting this transported base twist, we compute the twist of the end-effector relative to the base in the
base frame $B$ as,
\begin{equation}
  \begin{gathered}
    {}_{B}\mathbf{v}^{\mathrm{cmd}} = \mathbf{R}_B^{\top}\big(\mathbf{R}_E \mathbf{v}_E -
    {}_{W}\mathbf{v}_B - {}_{W}\boldsymbol{\omega}_B \times {}_{W}\mathbf{r}_{BE}\big),
    \qquad\arxivbreak
    {}_{B}\boldsymbol{\omega}^{\mathrm{cmd}} = \mathbf{R}_B^{\top}\big(\mathbf{R}_E
    \boldsymbol{\omega}_E - {}_{W}\boldsymbol{\omega}_B\big),
  \end{gathered}
  \label{eq:twistrel}
\end{equation}
where $\mathbf{v}_E$ and $\boldsymbol{\omega}_E$ are the linear and angular parts of
$\boldsymbol{\nu}_E$, and $\mathbf{R}_B$ and $\mathbf{R}_E$ are the orientations of the base and the end-effector in
$W$. This twist is passed as the end-effector command to the policy. The effect of base-motion compensation on the
end-effector tracking is evaluated in the Supplementary Text.

\subsubsection*{Multi-critic actor-critic reinforcement learning}
To ensure that the policy learns to traverse unstructured terrain while performing precise manipulation, we use
multi-critic actor-critic reinforcement learning~\cite{vijayan2025multicritic} that separates value
estimation for the
loco-manipulation task into two separate critics. This approach enables the critic networks to learn two value
functions, $V^{\mathrm{loco}}_{\theta}$ and $V^{\mathrm{mani}}_{\theta}$ while consuming the same latent
representation of the policy observations, as shown in Fig.~\ref{fig:architecture}A.
The reward terms associated with each critic group are listed in the Supplementary Text.
We compute the generalized advantage estimate~$\hat{A}^{g}_{t}$ for each critic group $g \in
\{\mathrm{loco}, \mathrm{mani}\}$ as
\begin{equation}
  \delta^{g}_{t} = r^{g}_{t} + \gamma\, V^{g}_{\theta}(\mathbf{o}_{t+1}) - V^{g}_{\theta}(\mathbf{o}_{t}),
  \qquad
  \hat{A}^{g}_{t} = \sum_{l=0}^\infty (\gamma \lambda)^{l}\, \delta^{g}_{t+l},
\end{equation}
where $\lambda$ is the smoothing factor of generalized advantage estimation~(GAE)~\cite{schulman2016high}.
To equalize the gradient scales of the individual task objectives, we compute the normalized group advantage
$\tilde{A}^{g}_{t}$
over the whole rollout. Finally, the effective advantage $\hat{A}_t$ is calculated as an average of the
normalized group advantages.

\subsubsection*{Loss function for multi-critic actor-critic reinforcement learning}
We optimize the policy and critics jointly with Proximal Policy Optimization~(PPO)~\cite{schulman2017proximal}. With
probability ratio $\rho_t(\theta) = \pi_{\theta}(\mathbf{a}_t \mid \mathbf{o}_t) /
\pi_{\theta_{\mathrm{old}}}(\mathbf{a}_t \mid \mathbf{o}_t)$ and clip range $\varepsilon$,
the clipped surrogate loss is
\begin{equation}
  \mathcal{L}^{\pi}(\theta) = -\mathbb{E}_{t}\Big[ \min\big(\rho_t \hat{A}_t,\; \mathrm{clip}(\rho_t,\, 1 -
  \varepsilon,\, 1 + \varepsilon)\, \hat{A}_t \big) \Big],
\end{equation}
and each critic minimizes a clipped value loss around its previous predictions,
\begin{equation}
  \begin{gathered}
    \mathcal{L}^{g}_{V}(\theta) = \mathbb{E}_{t}\Big[ \max\Big( \big(V^{g}_{\theta} -
        \hat{R}^{g}_t\big)^{2},\;\arxivbreak
        \big(V^{g}_{\mathrm{old}} + \mathrm{clip}(V^{g}_{\theta} - V^{g}_{\mathrm{old}},\, -\varepsilon,\,
    \varepsilon) - \hat{R}^{g}_t\big)^{2} \Big) \Big],
  \end{gathered}
\end{equation}
where $\hat{R}^{g}_t$ is the normalized target return. The total loss, which is minimized, is
\begin{equation}
  \mathcal{L} = \mathcal{L}^{\pi} + \tfrac{1}{2}\big(\mathcal{L}^{\mathrm{loco}}_{V} +
  \mathcal{L}^{\mathrm{mani}}_{V}\big) - c_{H}\, \mathcal{H}[\pi_{\theta}],
\end{equation}
where $c_{H}$ is the entropy coefficient, and $\mathcal{H}$ denotes the entropy bonus. At each policy
update, we collect rollouts of a fixed number of steps per agent (Supplementary Text) and perform multiple epochs of
optimization over the collected batch of data. The policy and critics are optimized using the Adam
optimizer~\cite{kingma2015adam} with an adaptive learning rate schedule that targets a desired Kullback–Leibler~(KL)
divergence between
consecutive policy updates. Optimization hyperparameters, the terrain and reward curricula, and the symmetry
augmentation are detailed in the Supplementary Materials.

\subsubsection*{Teacher-student training architecture}

\paragraph*{Teacher policy architecture}
The actor is
a feed-forward neural network that processes the three observation groups $\mathbf{o}_t$. Each
observation group $(\cdot) \in \{\mathrm{prop}, \mathrm{ext}, \mathrm{priv}\}$ is normalized element-wise with
its empirical mean $\bar{\mathbf{o}}^{(\cdot)}$ and standard deviation $\boldsymbol{\sigma}^{(\cdot)}$,
which are estimated over all experience collected during training,
\begin{equation}
  \mathbf{o}^{(\cdot)}_t \leftarrow \big(\mathbf{o}^{(\cdot)}_t - \bar{\mathbf{o}}^{(\cdot)}\big)
  \oslash \boldsymbol{\sigma}^{(\cdot)},
  \label{eq:learning-norm}
\end{equation}
where $\oslash$ denotes element-wise division. Hereafter, all observations entering a network are normalized,
and we omit the
normalization from the notation.

Before entering the actor, two encoders project the exteroceptive and privileged observations into
lower-dimensional latent spaces. The exteroceptive encoder $\mathcal{E}^{\mathrm{ext}}$ compresses height
measurements into a latent vector $\mathbf{z}^{\mathrm{ext}}_t =
\mathcal{E}^{\mathrm{ext}}(\mathbf{o}^{\mathrm{ext}}_t) \in \mathbb{R}^{128}$, and the privileged encoder
$\mathcal{E}^{\mathrm{priv}}$ projects the privileged information into a latent vector
$\mathbf{z}^{\mathrm{priv}}_t = \mathcal{E}^{\mathrm{priv}}(\mathbf{o}^{\mathrm{priv}}_t) \in
\mathbb{R}^{32}$. Each encoder has a single hidden layer, and every layer is followed by an exponential
linear unit (ELU) activation. The proprioceptive observations bypass the encoders and are concatenated with
the two latent vectors,
\begin{equation}
  \mathbf{x}_t = \big(\mathbf{o}^{\mathrm{prop}}_t,\; \mathbf{z}^{\mathrm{ext}}_t,\;
  \mathbf{z}^{\mathrm{priv}}_t\big) \in \mathbb{R}^{330}.
  \label{eq:learning-latent}
\end{equation}
The input $\mathbf{x}_t$ is processed by a three-layer multilayer perceptron (MLP) with ELU activations
(Supplementary Text), followed by a linear layer that outputs the mean
$\boldsymbol{\mu}_{\theta}(\mathbf{o}_t) \in
\mathbb{R}^{18}$ of a diagonal Gaussian action distribution,
\begin{equation}
  \pi_{\theta}(\mathbf{a}_t \mid \mathbf{o}_t) =
  \mathcal{N}\big(\boldsymbol{\mu}_{\theta}(\mathbf{o}_t),\,
  \mathrm{diag}(\boldsymbol{\sigma}_{a}^{2})\big),
  \label{eq:learning-policy}
\end{equation}
where $\boldsymbol{\sigma}_{a} \in \mathbb{R}^{18}$ is a state-independent, per-joint standard deviation.

\paragraph*{Student policy architecture}
During training, the teacher policy observes privileged information, such as body contact states, ground
friction coefficients, and external disturbances that are not accessible during real-world deployment.
Moreover, the teacher observes noiseless exteroceptive information that does not reflect sensor noise and
occlusions frequently encountered in real-world scenarios. We therefore distill the teacher with dataset aggregation 
(DAgger)~\cite{ross2011dagger} into a student policy that is deployed on the hardware, following the scheme in Fig.~\ref{fig:architecture}C.
The student does not observe privileged information and learns to handle noisy proprioceptive and exteroceptive
observations $\tilde{\mathbf{o}}^{\mathrm{prop}}_t \in \mathbb{R}^{163}$ and
$\tilde{\mathbf{o}}^{\mathrm{ext}}_t \in \mathbb{R}^{693}$, which we jointly denote by
$\tilde{\mathbf{o}}_t$. The student observations are detailed in the Supplementary Text.

Observing a dual history, consisting of a long-term and a short-term input-output history, has previously
been shown to enable system identification and state estimation in real-time control~\cite{li2025reinforcement}. The
long-term history enables adaptation to time-varying external disturbances, whereas the short-term history
encodes high-frequency actuator dynamics that are unobservable at the control frequency. We extend this LSIO
architecture to loco-manipulation by processing the long-term history of proprioceptive information with a
one-dimensional convolutional neural network (CNN) encoder, while the short-term history is contained in the
proprioceptive observations. At every control step, we collect a subset of the proprioceptive observations,
\begin{equation}
  \mathbf{h}_t = \big(\tilde{\mathbf{g}}_B,\; \tilde{\mathbf{q}}_t - \bar{\mathbf{q}},\;
  \mathbf{a}^{\mathrm{leg}}_{t-1},\; \mathbf{a}^{\mathrm{arm}}_{t-1}\big) \in \mathbb{R}^{39},
  \label{eq:student-obs-subset}
\end{equation}
where $\tilde{\mathbf{g}}_B$ is the noisy gravity vector projected into the base frame, $\bar{\mathbf{q}}$ is
the default joint configuration, and $\tilde{\mathbf{q}}_t$ are the noisy joint positions. From these, we
construct a long-term history that spans the past 2\,s,
\begin{equation}
  \mathbf{H}_t = \big(\mathbf{h}_t,\; \mathbf{h}_{t-2},\; \mathbf{h}_{t-4},\; \ldots,\;
  \mathbf{h}_{t-98}\big) \in \mathbb{R}^{50 \times 39}.
  \label{eq:student-history}
\end{equation}
The encoder $\Phi$ applies two one-dimensional convolutional layers along the time dimension, each followed by
layer normalization and rectified linear unit (ReLU) activation. A linear layer maps the flattened output to
the privileged latent vector of the student,
\begin{equation}
  \hat{\mathbf{z}}^{\mathrm{priv}}_t = \mathbf{W}\,\mathrm{vec}\big(\Phi(\mathbf{H}_t)\big) +
  \mathbf{b} \in \mathbb{R}^{32},
  \label{eq:student-lsio}
\end{equation}
where $\mathrm{vec}(\cdot)$ flattens its argument into a vector, and $\mathbf{W}$ and $\mathbf{b}$ are
the weights and bias of the linear layer. The noisy exteroceptive observations are processed by an encoder
similar to that of the teacher policy to obtain the exteroceptive latent vector
$\hat{\mathbf{z}}^{\mathrm{ext}}_t$. The student input
\begin{equation}
  \tilde{\mathbf{x}}_t = \big(\tilde{\mathbf{o}}^{\mathrm{prop}}_t,\;
    \hat{\mathbf{z}}^{\mathrm{ext}}_t,\;
  \hat{\mathbf{z}}^{\mathrm{priv}}_t\big) \in \mathbb{R}^{323},
  \label{eq:student-latent}
\end{equation}
consisting of noisy proprioceptive observations and two latent vectors, is processed by a three-layer
MLP with ELU activations, followed by a linear layer that outputs the student action
$\boldsymbol{\mu}_{\xi}(\tilde{\mathbf{o}}_t) \in \mathbb{R}^{18}$. The student action is mapped to joint-position
targets using the same nominal offsets and scaling factors as the teacher (Supplementary Text).

\paragraph*{Student policy loss function}
Since the student observes neither the privileged information nor the noiseless exteroceptive information,
its latent vectors should retain as much as possible of the information that is available to the teacher but
unobservable to the student. We therefore train a privileged decoder $\mathcal{D}^{\mathrm{priv}}$ and an
exteroceptive decoder $\mathcal{D}^{\mathrm{ext}}$ during distillation to reconstruct the teacher's
privileged and exteroceptive observations from the student's latent vectors and proprioceptive observations,
\begin{equation}
  \begin{gathered}
    \mathcal{L}^{\mathrm{priv}} =
    \mathrm{Huber}\big(\mathcal{D}^{\mathrm{priv}}(\hat{\mathbf{z}}^{\mathrm{priv}}_t,
    \tilde{\mathbf{o}}^{\mathrm{prop}}_t),\, \mathbf{o}^{\mathrm{priv}}_t\big),
    \qquad\arxivbreak
    \mathcal{L}^{\mathrm{ext}} =
    \mathrm{Huber}\big(\mathcal{D}^{\mathrm{ext}}(\hat{\mathbf{z}}^{\mathrm{ext}}_t,
      \hat{\mathbf{z}}^{\mathrm{priv}}_t, \tilde{\mathbf{o}}^{\mathrm{prop}}_t),\,
    \mathbf{o}^{\mathrm{ext}}_t\big),
  \end{gathered}
  \label{eq:student-recon}
\end{equation}
where $\mathrm{Huber}(\cdot,\cdot)$ denotes the Huber loss. In addition, the student learns to mimic the
actions of the teacher through supervised learning. The student parameters $\xi$ are optimized by minimizing
\begin{equation}
  \mathcal{L}(\xi) = \mathrm{Huber}\big(\boldsymbol{\mu}_{\xi}(\tilde{\mathbf{o}}_t),\,
  \boldsymbol{\mu}_{\theta}(\mathbf{o}_t)\big) + \mathcal{L}^{\mathrm{priv}} + \mathcal{L}^{\mathrm{ext}},
  \label{eq:student-loss}
\end{equation}
where $\boldsymbol{\mu}_{\theta}(\mathbf{o}_t)$ is the mean action of the teacher policy given its privileged
and non-noisy observations of the same state. Furthermore, the observation normalizers of the student are
initialized with those of the teacher. The distillation hyperparameters are listed in the Supplementary Text.

\subsubsection*{Objectives and design of the skill experiments}
The skill experiments test whether the low-level controller can serve as the action space of learned
high-level skills that require swift and dynamic motion, precision, and whole-body agility. In
this section, we define the hierarchical control problem and describe how the high-level policies were
obtained. We trained one high-level policy for each of three skills: swift target reaching, agile
throwing and cursive writing. Each high-level policy was trained with PPO in simulation on top of the frozen
low-level controller and evaluated in simulation and on hardware. We trained the skills in flat terrain, but
evaluated them in a variety of unstructured terrains. This makes the skills a test of the low-level
controller, as any loss of performance on other terrain then reflects how the low-level controller is
affected by terrain (Supplementary Text).

\subsubsection*{Hierarchical control with a frozen low-level controller}
\paragraph*{Hierarchical decision process}
Let $\pi^{\mathrm{L}}$ denote the low-level controller
presented in this work, the student policy $\boldsymbol{\mu}_{\xi}$. It maps its observation
$\mathbf{o}^{\mathrm{L}}_t = (\tilde{\mathbf{o}}_t, \mathbf{H}_t)$ and a command
\begin{equation}
  \mathbf{c}_t = \big(\mathbf{c}^{\mathrm{base}}_t,\, {}_{B}\mathbf{v}^{\mathrm{cmd}}_t,\,
  {}_{B}\boldsymbol{\omega}^{\mathrm{cmd}}_t\big) \in \mathcal{C} \subset \mathbb{R}^{9}
  \label{eq:ep_command}
\end{equation}
to the joint action $\mathbf{a}_t$. A high-level policy $\pi^{\mathrm{H}}(\mathbf{c}_t \mid
\mathbf{o}^{\mathrm{H}}_t)$ generates the commands that are input to the low-level controller. Because the
weights of $\pi^{\mathrm{L}}$ are fixed, the low-level controller becomes part of the environment of
$\pi^{\mathrm{H}}$~\cite{parr1998ham,levy2019hac}, whose transition kernel is
\begin{equation}
  \begin{gathered}
    \mathcal{T}^{\mathrm{H}}\big(\mathbf{s}^{\mathrm{H}}_{t+1} \mid \mathbf{s}^{\mathrm{H}}_t, \mathbf{c}_t\big) =
    \int_{\mathcal{A}} \pi^{\mathrm{L}}\big(\mathbf{a} \mid \mathbf{o}^{\mathrm{L}}(\mathbf{s}^{\mathrm{H}}_t),
    \mathbf{c}_t\big)\, \mathcal{T}\big(\mathbf{s}^{\mathrm{H}}_{t+1} \mid \mathbf{s}^{\mathrm{H}}_t, \mathbf{a}\big)\,
    \mathrm{d}\mathbf{a},
    \qquad\arxivbreak \mathbf{s}^{\mathrm{H}}_t = \big(\mathbf{s}_t, \mathbf{H}_t\big),
  \end{gathered}
  \label{eq:ep_hlkernel}
\end{equation}
where the state is augmented with the long-term observation history $\mathbf{H}_t$ of the low-level
controller (Eq.~\ref{eq:student-history}). The high-level policies use the mean action of $\pi^{\mathrm{L}}$
(Supplementary Text), so the integral reduces to a single action.
With $\pi^{\mathrm{L}}$ frozen, the high-level policy is trained with PPO~\cite{schulman2017proximal},
\begin{equation}
  J\big(\pi^{\mathrm{H}}\big) =
  \mathbb{E}_{\mathcal{T}^{\mathrm{H}},\, \pi^{\mathrm{H}}}\Big[\sum_{t=0}^{T} \gamma^{t}\, r^{\mathrm{H}}_t\Big],
  \qquad
  \pi^{\mathrm{H}\star} = \arg\max_{\pi^{\mathrm{H}}}\, J\big(\pi^{\mathrm{H}}\big),
  \label{eq:ep_hlobjective}
\end{equation}
and commands the low-level controller at 50\,Hz. Because $\pi^{\mathrm{H}}$ acts only through
$\pi^{\mathrm{L}}$, its optimal return is bounded by that of a policy $\pi$ that sets the joint targets directly,
$J(\pi^{\mathrm{H}\star}) \leq \max_{\pi} J(\pi)$.

\paragraph*{Command sources}
We define the command as an analytic feedforward term plus a residual
learned by $\pi^{\mathrm{H}}$~\cite{johannink2019residual},
\begin{equation}
  \mathbf{c}_t = \mathbf{c}^{\mathrm{ff}}_t + \mathbf{K}\,\mathbf{u}_t,
  \qquad \mathbf{u}_t \sim \pi^{\mathrm{H}}\big(\cdot \mid \mathbf{o}^{\mathrm{H}}_t\big),
  \label{eq:ep_residual}
\end{equation}
with $\mathbf{u}_t \in \mathbb{R}^{n_u}$ and a selection matrix $\mathbf{K} \in \mathbb{R}^{9 \times n_u}$
that selects the command terms that the
learned residual controls.
In the target-reaching motion, $\mathbf{c}^{\mathrm{ff}}_t = \mathbf{0}$ and $\mathbf{K} = \mathbf{I}_9$, as
the high-level policy generates the entire command. In throwing and cursive writing, the base command in
$\mathbf{c}^{\mathrm{ff}}_t$ is predefined at zero for throwing and a feedforward velocity for cursive
writing. Since the high-level policy does not control base commands, the base rows of $\mathbf{K}$ are zero;
however, the end-effector rows are non-zero and define their control gains.

In target reaching, the command is a target position and velocity that the end-effector has to achieve at a
specified time point. The policy observes the remaining time during execution through a phase variable. In
throwing, the policy is commanded to throw an object at a specified distance. This leaves the policy free to
control the throw trajectory and the object release state such that the object lands at the target.
In cursive writing, we define a proportional feedback law to control the end-effector trajectory with a
feedforward reference velocity to control the base motion. A high-level policy learns a residual action that
corrects this control law. The Supplementary Text details each high-level task.

\begin{smlist}
  Supplementary Text\\
  Figs. S1 to S3\\
  Tables S1 to S24\\
  Movie S1 to S3\\
  Data S1
\end{smlist}

\begin{acknowledgments}
  We thank Elena Krasnova for helping design the tray attachments, Filip Bjelonic for organizing the camera,
  Yuni Fuchioka for the teleoperated experiments with hybrid controllers and the videography during the outdoor
  experiments, Juliano Decico and Thiago Segreto for supporting the outdoor tests and the continued teleoperated
  experiments at various facilities, and Max Wilder-Smith for supporting the teleoperation stack for Meta Quest
  devices.
  \paragraph*{Funding:}
  This research was supported by ANYbotics AG and the Swiss National Science Foundation through the National
  Centre of Competence in Research Automation (NCCR Automation). This project also received funding under the European
  Union's Horizon Europe Framework Programme under grant agreement No~101121321.
  \paragraph*{Author contributions:}
  A.E.V. formulated the main ideas of multi-critic actor learning and the integration of exteroception for
  loco-manipulation, trained the controllers, and developed the deployment software for the low-level controllers.
  A.E.V. also developed the virtual-reality-based teleoperation stack for arm and locomotion control, formulated the
  high-level experiments, and supported the hardware evaluations of the high-level skills. E.P. designed the
  high-level skills, trained the corresponding policies, performed comparisons with existing baselines, developed
  the deployment software for the high-level skills, designed the evaluation metrics, and conducted the hardware
  experiments. A.C. refined the ideas and contributed to the formulation of evaluation metrics and the definition
  of comparisons for the high-level skills. All authors refined the ideas, contributed to experiment design,
  analyzed the data, and wrote the paper.
  \paragraph*{Competing interests:}
  The authors declare that they have no competing interests.
  \paragraph*{Data and materials availability:}
  All data needed to evaluate the conclusions in the paper are present in the paper or the Supplementary
  Materials.
\end{acknowledgments}

\end{document}